\documentclass[letterpaper, 10 pt, conference]{ieeeconf}  

\IEEEoverridecommandlockouts                              

\makeatletter
\let\labelindent\undefined

\makeatother

\usepackage{amsmath,amsfonts,bm}

\def\1{\bm{1}}

\DeclareMathAlphabet{\mathsfit}{\encodingdefault}{\sfdefault}{m}{sl}
\SetMathAlphabet{\mathsfit}{bold}{\encodingdefault}{\sfdefault}{bx}{n}

\usepackage{url}
\usepackage{times}
\usepackage{overpic}

\usepackage{multicol}
\usepackage{balance}

\usepackage[inline]{enumitem}

\usepackage{multicol}
\usepackage{amssymb}
\usepackage{bm}
\usepackage{amsmath}
\usepackage{amsthm}
\usepackage{graphicx}
\usepackage[dvipsnames]{xcolor}
\usepackage{import}
\usepackage{mathtools}
\usepackage{svg}
\usepackage{soul}
\usepackage{makecell}
\usepackage{multirow}
\usepackage{array}
\usepackage{colortbl}
\usepackage{siunitx}
\usepackage{adjustbox}
\usepackage{subcaption}  
\usepackage{adjustbox}
\usepackage{booktabs}
\usepackage{tabularx}
\usepackage[nolist]{acronym} 
\usepackage{tikz}
\usepackage[ruled, vlined]{algorithm2e}
\usepackage{mdframed}
\usepackage[most]{tcolorbox}
\usepackage{booktabs}
\usepackage{makecell}
\usepackage{pifont}
\usepackage{adjustbox}
\usepackage{xcolor}
\usepackage[noadjust]{cite}  
\usepackage[bookmarks=true]{hyperref}
\usepackage[capitalise,sort&compress]{cleveref}
\crefname{figure}{Fig.}{Figs.}
\crefname{table}{Table}{Tables}

\definecolor{lightlightsteelblue}{rgb}{0.88,0.92,0.97}
\definecolor{verylightsteelblue}{rgb}{0.94,0.96,0.99}
\definecolor{conditionframe}{rgb}{0.45,0.55,0.70}

\tcbset{
  remarkbox/.style={
    enhanced, breakable,
    colback=gray!5, colframe=gray!50,
    boxrule=0pt, leftrule=2pt, arc=2pt,
    left=8pt, right=8pt, top=6pt, bottom=6pt,
  },
  conditionbox/.style={
    enhanced, breakable,
    colback=verylightsteelblue, colframe=blue!15!gray!35!white,
    boxrule=0pt, leftrule=2pt, arc=2pt,
    left=8pt, right=8pt, top=6pt, bottom=6pt,
  }
}

\newtheorem{condition-inner}{Condition}

\usetikzlibrary{arrows.meta}

\newcommand{\trsp}{\mathsf{T}}  

\newcommand{\euclideanspace}{\mathbb{R}}

\newcommand{\manifold}{\mathcal{M}}
\newcommand{\tangentspace}[2]{\mathcal{T}_{#1}#2}

\newcommand{\norm}[2]{\| #2\|_{#1}}  
\newcommand{\expmapblank}[1]{\text{Exp}_{#1}}  
\newcommand{\logmapblank}[1]{\text{Log}_{#1}}  

\newcommand{\Ad}{\operatorname{Ad}}

\newcommand{\lalg}{\mathfrak{m}}                  
 
\newcommand{\skewsym}[1]{[\bm{#1}]_{\times}}
\newcommand{\SOthree}{\mathrm{SO}(3)}
\newcommand{\SEthree}{\mathrm{SE}(3)}
\NewDocumentCommand{\tw}{s o m}{%
  \IfNoValueTF{#2}{\bm{\xi}_{#3}}{\prescript{#2}{}{\bm{\xi}}_{#3}}%
  \IfBooleanT{#1}{}%
}

\usepackage[colorinlistoftodos]{todonotes}

\newtheoremstyle{boldremark}
  {}{}                  
  {\normalfont}          
  {}                    
  {\bfseries}            
  {.}                   
  { }                   
  {}                    

\theoremstyle{boldremark}

\definecolor{grayblue}{HTML}{8BA4E1}

\definecolor{globaltint}{HTML}{EAF1F8}
\definecolor{bodytint}{HTML}{FBF0E6}

\newcommand{\cmark}{\textcolor{teal!70!black}{\ding{51}}}
\newcommand{\pmark}{\textcolor{yellow!90!black}{\ding{51}}}
\newcommand{\xmark}{\textcolor{red!70!black}{\ding{55}}}
\newcommand{\cmarkstar}{\textcolor{teal!70!black}{\ding{51}}$^{*}$}

\begin{document}

\title{\LARGE \bf Mind the Manifold: Representation Choices in \\Learning Stable Full-Pose Dynamical Systems
}

\author{Hanning Yang, Rodrigo P\'erez Dattari, and No\'emie Jaquier%
\thanks{All authors are with the Department of Robotics, Perception and Learning,
        KTH Royal Institute of Technology.
        Corresponding author: {\tt\footnotesize hanningy@kth.se}.}%
}


\maketitle
\thispagestyle{empty}
\pagestyle{empty}

\begin{abstract}
Learning dynamical systems is a promising route to full-pose robot motion policies that are expressive, safe, and generalizable. These properties arise from inductive biases that capture the non-Euclidean geometry of the state space and enforce convergence to a goal pose. Integrating them raises several design choices whose practical consequences remain unclear. In this paper, we analyze these alternatives theoretically and compare them empirically along four axes: manifold representation of the pose, tangent space in which velocities are learned, velocity reference frame, and velocity parametrization. We compare three full-pose dynamical systems: one without stability guarantees and two stable systems based on diffeomorphisms defined on the Lie algebra or directly on the manifold. Our results indicate that homogeneous matrices, unit quaternions, and unit dual quaternions perform interchangeably, while Euler angles degrade sharply near gimbal lock. In contrast, the diffeomorphism proves decisive: defining it directly between manifolds, with velocities learned in the tangent space of the current state, yields the highest accuracy across all models. Source code will be released at \url{https://mind-the-manifold.github.io}.
\end{abstract}

\section{Introduction}

Learning dynamical systems is a promising route to expressive robot motion policies complemented with strong inductive biases. Such biases enhance generalization, robustness, safety, and data efficiency, which matter increasingly as more expressive policies often appear to require larger amounts of data to perform reliably.
This paper focuses on two inductive biases that are central to robot motion generation: geometry and stability.

Geometry is inherent to learning robot motion policies, especially when controlling the pose of the end-effector~\cite{jaquier2027riemannian,urain2023se,braun2024riemannian,Lee_2024,bakker2026curve,zhang2022learning,urain2022learning,perezdattari2026letdynamicsflowstable}. Poses are composed of a Euclidean position component in $\mathbb{R}^{3}$ and an orientation component typically represented by either a rotation matrix or a unit quaternion, both of which intrinsically belong to non-Euclidean spaces that can be treated either as Lie groups or Riemannian manifolds~\cite{lee2012introductiontosmoothmanifolds,lee2018introductiontoriemannianmanifolds,jaquier2027riemannian}. Less explored alternatives include unit dual quaternions, which unify position and orientation in a single non-Euclidean representation~\cite{adorno2017robot}. 
Learning full-pose policies therefore requires formulating the underlying dynamical system on a smooth manifold using Lie group theory or Riemannian geometry. 
Incorporating this geometrical knowledge ensures that the learned dynamics evolve consistently with the geometry of the chosen state representation, thus guaranteeing the generation of valid motions by construction. This contrasts with approaches that treat orientations as Euclidean variables, which either predict states outside the manifold, e.g., quaternions lose their unit norm and rotation matrices their orthogonality, or rely on singular local parametrizations, as with the $3$-parameter Euler angles.\looseness-1

\begin{figure}[t]
    \centering
    \includegraphics[width=.85\columnwidth]{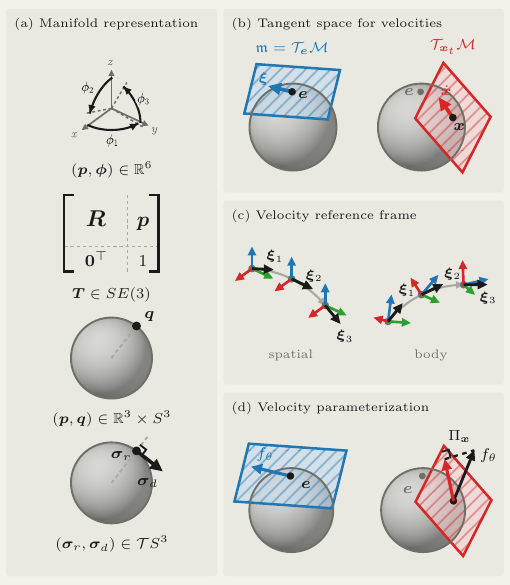}
    \caption{Overview of the representation choices for learning full-pose dynamical systems organized into four axes.}
    \label{fig:cover}
    \vspace{-0.5cm}
\end{figure}

Stability naturally arises in tasks where the robot must reliably reach a desired state, e.g., an end-effector pose for grasping an object. Modeling this state as an asymptotically stable equilibrium guarantees convergence from any initial condition, while the path towards this equilibrium is learned from data~\cite{khansari2011learning,neumann15:learningDSdiffeo,perrin2016fast,kolter2019learning,rana2020euclideanizing,perez2023stable}. This separation between guaranteed convergence and learned motion path is a key advantage of the dynamical-systems formulation. However, imposing such guarantees when learning full-pose policies requires extending the stability conditions to non-Euclidean spaces~\cite{lee2025behavior,zhang2022learning,urain2022learning,perezdattari2026letdynamicsflowstable,li2025elastic,perez2024puma}.
Similarly to the Euclidean case, stable dynamical systems on manifolds are typically obtained either by learning a Lyapunov function on the manifold~\cite{li2025elastic}, or, more commonly, by learning a diffeomorphism---parameterized by an invertible neural network---that transfers the stability properties of a simple system in a latent space onto the target demonstration space~\cite{zhang2022learning,urain2022learning,perezdattari2026letdynamicsflowstable,beikmohammadi2024neuralcontractivedynamicalsystems}.
The latter either exploit the Lie-group structure to map the manifold onto a Euclidean representation compatible with standard invertible networks~\cite{urain2022learning,perezdattari2026letdynamicsflowstable}, or learn diffeomorphisms between manifolds using manifold neural ODEs~\cite{zhang2022learning,lou2020neuralmanifoldordinarydifferential}. 

Combining geometry and stability inductive biases for learning stable dynamical systems on manifolds thus raises a series of open questions. Which pose and velocity representations should be used? Which construction should be used to extend stability guarantees to manifolds? Finally, how do these choices affect the learned dynamics?
This paper sets out to answer these questions through a rigorous theoretical analysis of the candidate approaches, complemented by a systematic empirical comparison along four
axes.

First, we compare four \emph{manifold representations} of the pose: (a) positions paired with Euler angles on $\euclideanspace^6$, serving as a fully Euclidean baseline, (b) homogeneous matrices on $\SEthree$, (c) positions paired with unit quaternions on $\euclideanspace^3 \times \mathcal{S}^3$, and (d) unit dual quaternions on $\mathcal{TS}^3$, an representation used in optimal control and robot modeling~\cite{ozgur2016kinematic,adorno2017robot,silva2022dynamics,recalde2025dq} that remains largely unexplored for learning dynamical systems. Second, we consider the \emph{tangent space} in which velocities are defined, either (a) in the tangent space at the current state, or (b) in the Lie algebra. Third, we analyze the velocity \emph{reference frames}, defined as either (a) the body, or (b) the spatial frame. Fourth, we evaluate two \emph{velocity parameterizations} for the learned vector field, which outputs either (a) Lie algebra coordinates~\cite{urain2022learning,perezdattari2026letdynamicsflowstable}, or (b) ambient-space vectors~\cite{zhang2022learning,perez2024puma}, projected onto one of the aforementioned tangent spaces. We carry out this analysis and comparison across three types of models: (1) a full-pose dynamical system, which admits every combination of the four axes (Section~\ref{sec:DesignChoicesDS}), and (2)-(3) two stable full-pose dynamical systems with learned diffeomorphisms defined either on Euclidean representations~\cite{urain2022learning}, or between manifolds~\cite{zhang2022learning} (Section~\ref{sec:StableManifoldDS}). 

The main findings from our experiments (Section~\ref{sec:experiments}) are twofold. First, all manifold representations and velocity reference frames perform interchangeably with the exception of Euler angles, whose performance degrades sharply near gimbal lock. Second, the decisive choice is in the geometry of the learned diffeomorphism, as defining it between manifolds with velocities learned at the tangent space of the current state yields the highest accuracy across all models.

\section{Preliminaries} 

\subsection{Learning (Stable) Dynamical Systems}
\label{sec:stable-systems}
We consider dynamical systems of the form
\begin{equation}
    \label{eq:dynamical-system}
    \dot{\bm{x}}_t = \frac{d \bm{x}_t}{dt} = f(\bm{x}_t)
\end{equation}
where $\bm{x}_t$ is the state of the system at time $t$. Given a fixed set of demonstrations consisting of rollouts of~\eqref{eq:dynamical-system}, the objective is to approximate $f$ with a neural network $f_{\theta}$ parameterized by $\theta$. This is achievable by minimizing the error between the demonstrated and learned velocity distributions via behavior cloning as described, e.g., in~\cite[Sec.~F]{perez2023stable}.

An equilibrium $\bm{x}_{\text{e}}$ of a dynamical system~\eqref{eq:dynamical-system} is \emph{asymptotically stable} if trajectories starting sufficiently near $\bm{x}_{\text{e}}$ remain in its vicinity and converge as $\lim_{t\to\infty} \lVert \bm{x}_t - \bm{x}_{\text{e}} \rVert = 0$. Asymptotic stability is \emph{local} if it holds in a neighborhood of $\bm{x}_{\text{e}}$ and \emph{global} if it holds in the entire state space. A sufficient condition is the existence of a Lyapunov function $V$ that is positive definite and decreasing along trajectories, i.e.,
\begin{equation}\label{eq:lyapunov-conditions}
    \begin{split}
        V(\bm{x}_{\text{e}}) &= 0, \qquad V(\bm{x}_t) > 0, \quad \forall \bm{x}_t \neq \bm{x}_{\text{e}}, \\
        \dot{V}(\bm{x}_{\text{e}}) &= 0, \qquad \dot{V}(\bm{x}_t) < 0, \quad \forall \bm{x}_t \neq \bm{x}_{\text{e}},
    \end{split}
\end{equation}
in a neighborhood of $\bm{x}_{\text{e}}$ for local stability, or on the entire state space with $V$ additionally radially unbounded, i.e., $V(\bm{x}_t) \rightarrow \infty$ as $\|\bm{x}_t\| \rightarrow \infty$, for global stability.

We focus on methods that enforce asymptotic stability through latent Lyapunov functions, i.e., by transferring the stability of a simple latent system onto the task space where demonstrations are provided. The latent space $\mathcal{Y}$ is specified via a diffeomorphic mapping ${\psi_{\theta} \!:\! \mathcal{X}\! \to\! \mathcal{Y}}$, i.e., a smooth and invertible mapping with a smooth inverse, parameterized by an invertible neural network~\cite{dinh2017density,chen2019neuralordinarydifferentialequations}. Task-space and latent dynamics are then related through the pushforward $\dot{\bm{y}}_t = \bm{J}_{\psi_{\theta}}(\bm{x}_t)\dot{\bm{x}}_t$ and its inverse 
\begin{equation}
\label{eq:inv-pushforward}
\dot{\bm{x}}_t =
\bm{J}^{-1}_{\psi_{\theta}}(\bm{x}_t)\dot{\bm{y}}_t,
\end{equation}
where $\bm{J}_{\psi_{\theta}}(\bm{x}_t)$ is the Jacobian of $\psi_{\theta}$ at $\bm{x}_t$. 
As the two dynamical systems are equivalent under a change of coordinates, properties such as asymptotic stability transfer from the latent to the task space, thus being guaranteed by construction~\cite{neumann15:learningDSdiffeo,perrin2016fast,rana2020euclideanizing}.

\subsection{Geometric Foundations of Non-Euclidean Dynamics}
\label{subsec:GeometricFoundations}
State spaces in robotics frequently lie on \emph{smooth manifolds}, rather than on the flat, Euclidean space $\mathbb{R}^n$, with rigid-body poses as a common example. Unlike $\mathbb{R}^n$, these spaces are curved and admit no global coordinate chart. Therefore, operations such as addition, averaging, or linear interpolation are no longer well-defined. Dynamical systems on smooth manifolds instead rely on tools from Lie group theory or Riemannian geometry, which we introduce shortly.

\subsubsection{Smooth Manifolds} 
A smooth manifold $\manifold$ of dimension $n$ is a topological space that locally, but not necessarily globally, resembles the Euclidean space $\mathbb{R}^n$. The tangent space $\tangentspace{\bm{x}}{\manifold}$ at $\bm{x} \!\in\! \manifold$ is the $n$-dimensional vector space consisting of the velocities of all smooth curves on $\manifold$ passing through $\bm{x}$. The collection of all tangent spaces forms the tangent bundle $\tangentspace{}{\manifold}$. \emph{Geodesics} are the manifold analogues of Euclidean straight lines, i.e., locally length-minimizing curves. A dynamical system on $\manifold$ is described as a vector field, i.e., a smooth map assigning a velocity $\dot{\bm{x}}_t \in \tangentspace{\bm{x}}{\manifold}$ to each state $\bm{x}_t \in \manifold$.  

\subsubsection{Lie Groups}

A \emph{Lie group} $\manifold$ is a smooth manifold that is also a group in the algebraic sense. Its Lie algebra $\lalg$ is the tangent space $\tangentspace{\text{e}}{\manifold}$ at the identity element endowed with a Lie bracket, a bilinear, anti-symmetric map $[\cdot,\cdot]\!:\!\lalg\!\times\!\lalg\!\to\!\lalg$ satisfying the Jacobi identity. 
The group structure allows constructions defined around the identity to be transferred to any other point by \emph{left} or \emph{right translation}, i.e., by composing with a group element on the left or right as $\bm{y} \mapsto \bm{x}\bm{y}$ or $\bm{y} \mapsto \bm{y}\bm{x}$.
Moreover, the tangent bundle of a Lie group is trivializable, i.e., it is isomorphic to $\manifold\times\tangentspace{\bm{e}}{\manifold}$. Therefore, every tangent space $\tangentspace{\bm{x}}{\manifold}$ can be identified with $\tangentspace{\bm{e}}{\manifold}$ either via left or right translation and a tangent velocity $\dot{\bm{x}} \in \tangentspace{\bm{x}}{\manifold}$ can be represented in the Lie algebra as the left- or right-trivialized velocity $\bm{\xi} = \bm{x}^{-1}\dot{\bm{x}}$, or $\boldsymbol{\xi} = \dot{\bm{x}}\bm{x}^{-1}$.

The \emph{Lie-group exponential map} $\exp\!:\! \lalg \!\to\! \manifold$ is defined through the group structure. Specifically, every $\bm{\xi} \!\in\! \lalg$ determines a smooth curve $\gamma_{\bm{\xi}}\!:\! \mathbb{R} \!\to\! \manifold$ that starts at the identity with velocity $\bm{\xi}$ and respects the group operation, $\gamma_{\bm{\xi}}(t + s) \!=\! \gamma_{\bm{\xi}}(t)\,\gamma_{\bm{\xi}}(s)$. 
The exponential map returns the point reached along this curve at unit time, $\exp(\bm{\xi}) \!=\! \gamma_{\bm{\xi}}(1)$.
As the exponential map is generally not globally injective, its inverse, the \emph{logarithmic map} $\log\!:\! U\! \subseteq \!\manifold\! \to \!\lalg$, is only locally defined on a region $U$ where $\exp$ is invertible. 
Finally, the \emph{adjoint operator} $\Ad_{\bm{x}} \!:\! \lalg \!\to\! \lalg$ is a state-dependent change of basis on the Lie algebra. For poses, it converts a velocity expressed in the body frame, which moves with the state, into the same velocity in the spatial frame, which is fixed.

A Lie group can be endowed with a Riemannian metric, in which case it is simultaneously a Lie group and a Riemannian manifold. Note that the two exponential and logarithmic maps coincide only for particular choices of metric.

\subsubsection{Riemannian Manifolds}
A \emph{Riemannian manifold} is a pair $(\manifold, g)$ of a smooth manifold $\manifold$ and a Riemannian metric $g$, i.e., a smoothly-varying inner product $\langle \cdot,\cdot \rangle_{\bm{x}}: \tangentspace{\bm{x}}{\manifold} \times \tangentspace{\bm{x}}{\manifold} \to \mathbb{R}$. It defines the norm of a tangent vector, $\|\bm{v}\|_{\bm{x}} = \sqrt{\langle \bm{v}, \bm{v} \rangle_{\bm{x}}}$.
The \emph{Riemannian exponential map}, $\expmapblank{\bm{x}}\!:\! \tangentspace{\bm{x}}{\manifold}\!\to\!\manifold$ maps a tangent vector $\bm{u}$ to the point reached by following the geodesic starting at $\bm{x}$ with initial velocity $\bm{u}$, at a distance $\|\bm{u}\|_{\bm{x}}$ from $\bm{x}$. Similar to the Lie group exponential map, it is generally not globally injective, and its inverse, the \emph{logarithmic map}, $\logmapblank{\bm{x}}\!:\! U_{\bm{x}} \!\to\! \tangentspace{\bm{x}}{\manifold}$, is defined on a sufficiently small neighborhood $U_{\bm{x}}\!\subseteq\manifold$ of $\bm{x}$.

\section{Representation Choices for Learning Dynamical Systems on Manifolds}
\label{sec:DesignChoicesDS}
This section presents the main representation choices for learning dynamical systems whose states are rigid-body poses. We organize these representation choices into four axes, illustrated in Figure~\ref{fig:cover}: (1) the \emph{manifold representation} of the pose, (2) the \emph{tangent space} in which velocities are learned, (3) the velocity \emph{reference frame}, and (4) the \emph{velocity parametrization}. Each is detailed in the following subsections, and their combinations for learning unconstrained and stable dynamical systems are evaluated experimentally in Section~\ref{sec:experiments}.

\subsection{Manifold Representation of the Pose} 
\label{subsec:manifold-repr}

\begin{table*}[htbp]
\centering
\caption{Summary of the compared pose representations. All have $6$ degrees of freedom (dimensions $-$ $\#$ of constraints).}
\label{tab:representations}
\begin{tabular}{@{}lcccc@{}}
\toprule
 & \textbf{Position \& Euler angle} & \textbf{Homogeneous matrix} & \textbf{Position \& unit quaternion} & \textbf{Unit dual quaternion} \\
\midrule
Manifold $\manifold$
  & $\mathbb{R}^6$
  & $\SEthree$
  & $\mathbb{R}^3 \times \mathcal{S}^3$
  & $\mathcal{TS}^3$ \\
Lie algebra $\lalg$
  & $\euclideanspace^6$
  & $\left\{ \left(\begin{smallmatrix} [\bm{\omega}]_\times & \bm{v} \\ \bm{0}^\top & 0 \end{smallmatrix}\right) : \bm{\omega}, \bm{v} \in \euclideanspace^3 \right\}$
  & $\left\{ (\bm{v}, (0, \bm{\omega})) : \bm{v}, \bm{\omega} \in \euclideanspace^3 \right\}$
  & $\left\{ (0, \bm{\omega}) + \varepsilon\,(0, \bm{v}) : \bm{\omega}, \bm{v} \in \euclideanspace^3 \right\}$ \\[4pt]
\midrule
Dimensions
  & $6$ & $16$ & $7$ & $8$ \\
Constraints ($\#$ of)
  & --- (0)
  & $\bm{R}^\top\bm{R} = \bm{I},\ \det\bm{R} = 1$ (6)
  & $\lVert \bm{q} \rVert = 1$ (1)
  & $\lVert \bm{\sigma}_r \rVert = 1,\ \bm{\sigma}_r^\top \bm{\sigma}_d = 0$ (2) \\

Coupling
  & None & Rotation acts on translation & None & Rotation acts on translation \\
Unique
  & \xmark
  & \cmark
  & \pmark \ (up to sign)
  & \pmark \ (up to sign) \\
Singularity-free
  & \xmark & \cmark & \cmark & \cmark \\
\bottomrule
\end{tabular}
\vspace{-0.4cm}
\end{table*}

We compare four pose representations, summarized in Table~\ref{tab:representations}: (a) positions and Euler angles on $\euclideanspace^6$; (b) homogeneous matrices on $\SEthree$; (c) positions and unit quaternions on the product of manifolds $\mathbb{R}^{3} \!\times\! \mathcal{S}^{3}$; and (d) unit dual quaternions on the tangent bundle $\mathcal{TS}^{3}$. The first is a fully Euclidean baseline, while the remaining three are treated as Lie groups.


\subsubsection{Positions and Euler Angles on \texorpdfstring{$\euclideanspace^{6}$}{R⁶}}

Euler angles parametrize an orientation as a sequence of three rotations about specified coordinate axes. Specific rotation axis sequences give rise to the different Euler-angle conventions, e.g., the roll-pitch-yaw angles commonly used in robotics. The main appeal of Euler angles is interpretability, as each parameter corresponds to a rotation about coordinate axes, which makes orientations convenient to read and specify. However, this comes at the cost of the limitations inherent to any $3$-parameter representation of orientation~\cite{stuelpnagel1964params3d}. Specifically, Euler angles exhibit singularities at which one degree of freedom is lost and discontinuities due to angle wrapping. Since every triple of angles is a valid orientation, the state space $\euclideanspace^{6}$ of positions and Euler angles can be treated as flat, and predicted states never leave the representation. The neglected geometry instead manifests itself as distorted distances and interpolations, and as erratic behavior near singularities and wrapping boundaries.

\subsubsection{Homogeneous Matrices on \texorpdfstring{$\SEthree$}{SE(3)}}
Among the most common pose representations in robotics, homogeneous matrices are elements of the special Euclidean group
\begin{equation}
    \SEthree = \left\{
     \left(\begin{matrix} \bm{R} & \bm{p} \\ \bm{0}^{\top} & 1 \end{matrix}\right)
    : \bm{R} \in \SOthree,\ \bm{p} \in \mathbb{R}^{3} \right\},
\end{equation}
where ${\SOthree \!=\! \{\bm{R} \in \mathbb{R}^{3 \times 3} : \bm{R}^{\top}\bm{R} = \bm{I},\ \det\bm{R} = 1\}}$ is the special orthogonal group. Denoting a homogeneous matrix as the pair $(\bm{R}, \bm{p})$, the group composition is ${(\bm{R}_1, \bm{p}_1)(\bm{R}_2, \bm{p}_2) \!=\! (\bm{R}_1\bm{R}_2, \bm{R}_1\bm{p}_2 \!+\! \bm{p}_1)}$. As the rotation acts on the translation, $\SEthree$ is 
the semidirect product $\euclideanspace^{3} \rtimes \SOthree$. The elements of the Lie algebra $\mathfrak{se}(3)$ of $\SEthree$ are $\bm{\xi} = \left(\begin{smallmatrix} [\bm{\omega}]_\times & \bm{v} \\ \bm{0}^\top & 0 \end{smallmatrix}\right)$, 
where $\bm{\omega} \!\in\! \euclideanspace^{3}$ and $\bm{v} \!\in\! \euclideanspace^{3}$ are the angular and linear velocities, respectively, and $\skewsym{\omega} \in \euclideanspace^{3 \times 3}$ is the skew-symmetric matrix of $\bm{\omega}$. For brevity, we refer to~\cite{sola2021microlietheorystate} for the expressions of the exponential and logarithmic maps.



The main advantage of this representation is the one-to-one correspondence between homogeneous matrices and rigid-body transformations, in contrast to the many-to-one nature of Euler angles and the sign ambiguity of unit (dual) quaternions. However, this comes at the cost of high redundancy, as $6$ degrees of freedom are encoded in $16$ constrained matrix entries, thereby introducing a computational overhead, e.g., for matrix multiplications, compared to more compact representations such as unit quaternions~\cite[Ch.~3.3]{jaquier2027riemannian}.

\subsubsection{Positions and Unit Quaternions on \texorpdfstring{$\mathbb{R}^3 \!\times\! \mathcal{S}^{3}$}{R³ × S³}}
Unit quaternions provide a $4$-parameter encoding of orientation which, combined with a
position $\bm{p} \in \euclideanspace^{3}$, describes a $7$-parameter rigid-body transformation. Geometrically, the set of unit quaternions forms the $3$-sphere
\begin{equation}
    \mathcal{S}^{3} = \left\{ \bm{q} = (q_{w}, \bm{q}_{v}) \in \euclideanspace^{4} :
    \norm{}{\bm{q}} = 1 \right\},
\end{equation}
where $q_{w} \in \euclideanspace$ and $\bm{q}_{v} \in \euclideanspace^{3}$ are the scalar and vector parts of $\bm{q}$. Its tangent space $\tangentspace{\bm{q}}{\mathcal{S}^{3}} = \left\{ \bm{u} \in \euclideanspace^{4} : \bm{u}^{\top} \bm{q} = 0 \right\}$ is the hyperplane orthogonal to $\bm{q}$.

Equipped with the quaternion product, $\mathcal{S}^{3}$ is a Lie group whose Lie algebra is the space of pure quaternions ${\mathfrak{s}^3\!=\!\{(0, \bm{w}) : \bm{w} \in \euclideanspace^{3}\} \cong \euclideanspace^{3}}$, and $\euclideanspace^3 \times \mathcal{S}^3$ is a direct product of Lie groups, whose composition acts componentwise,
$(\bm{p}_1, \bm{q}_1)(\bm{p}_2, \bm{q}_2) \!=\! (\bm{p}_1 \!+\! \bm{p}_2, \bm{q}_1 \bm{q}_2)$. Exponential and logarithmic maps are given in~\cite{sola2021microlietheorystate}. Equipped instead with the metric induced by the Euclidean inner product inherited from the ambient space $\euclideanspace^{4}$, $\mathcal{S}^{3}$ is a Riemannian manifold~\cite[Ch.~3.3]{jaquier2027riemannian}. As this metric is bi-invariant under the quaternion product, both viewpoints yield identical geodesics and the group and Riemannian exponential maps coincide~\cite[Ch.~21.4]{gallier2020differential}. In this work, we primarily consider the Lie group viewpoint.
$(\bm{p}_1, \bm{q}_1)(\bm{p}_2, \bm{q}_2) \!=\! (\bm{p}_1 \!+\! \bm{p}_2, \bm{q}_1 \bm{q}_2)$. Exponential and logarithmic maps are given in~\cite{sola2021microlietheorystate}. Equipped instead with the metric induced by the Euclidean inner product inherited from the ambient space $\euclideanspace^{4}$, $\mathcal{S}^{3}$ is a Riemannian manifold~\cite[Ch.~3.3]{jaquier2027riemannian}. As this metric is bi-invariant under the quaternion product, both viewpoints yield identical geodesics and the group and Riemannian exponential maps coincide~\cite[Ch.~21.4]{gallier2020differential}. In this work, we adopt the Lie group viewpoint.

While unit quaternions are a compact and singularity-free representation, it is a double cover of $\SOthree$, i.e., $\pm\bm{q}$ represent the same orientation, and the resulting sign ambiguity must be resolved explicitly to avoid artificial discontinuities and unnecessarily long interpolation paths.


\subsubsection{Unit Dual Quaternions on \texorpdfstring{$\mathcal{TS}^3$}{TS³}}

Unit dual quaternions extend unit quaternions to combine rotation and translation in a single representation. A dual quaternion is 
${\bm{\sigma} \!=\! \bm{\sigma}_r + \varepsilon \bm{\sigma}_d}$, where $\bm{\sigma}_r$ and $\bm{\sigma}_d$ are ordinary quaternions, referred to as the real and dual parts, and $\varepsilon$ is the dual unit with $\varepsilon^2 \!=\! 0$ and $\varepsilon \!\neq\! 0$.
A unit dual quaternion satisfies $\bm{\sigma}\bm{\sigma}^{*}=1$, where $\bm{\sigma}^{*}=\bm{\sigma}_r^{*}+\varepsilon\bm{\sigma}_d^{*}$ denotes the quaternion conjugate~\cite{adorno2017robot}. This condition is equivalent to restricting the real part to have a unit norm, i.e., $\bm{\sigma}_r\!\in\!\mathcal{S}^3$, and the real and dual parts to be orthogonal, i.e., $\bm{\sigma}_d\!\in\!\mathcal{T}_{\bm{\sigma}_r}\mathcal{S}^3$. Hence, the set of unit dual quaternions can be identified with the tangent bundle
\begin{equation}
    \mathcal{TS}^{3} = \left\{ (\bm{\sigma}_r, \bm{\sigma}_d) \in \euclideanspace^{8}: \norm{}{\bm{\sigma}_r} = 1, \;
    \bm{\sigma}_r^{\top} \bm{\sigma}_d = 0 \right\}.
\end{equation}

Unit dual quaternions represent rigid transformations with $8$ parameters subject to $2$ constraints, i.e., one parameter and one constraint more than $\mathbb{R}^3 \!\times\! \mathcal{S}^{3}$. In exchange, they couple position and orientation in a single representation, which is advantageous to treat the rigid motion as a whole, e.g., for screw-based interpolation, where rotation and translation evolve jointly along the interpolated motion.
Analogously to unit quaternions, unit dual quaternions double-cover $\SEthree$, i.e., $\pm\bm{\sigma}$ represent the same rigid-body transformation, so that the sign ambiguity must be handled consistently.

The manifold $\mathcal{TS}^{3}$ is a Lie group under the dual quaternion product~\cite{wang2012structureofUDQ}. Differentiating ${\bm{\sigma}\bm{\sigma}^* \!=\! 1}$ yields the tangent space  ${\tangentspace{\bm{\sigma}}{\mathcal{TS}^3} \!=\! \left\{ 
    \dot{\bm{\sigma}} \in \euclideanspace^8 : 
    \dot{\bm{\sigma}}\bm{\sigma}^* + \bm{\sigma}\dot{\bm{\sigma}}^* = 0 
\right\}}$, and the Lie algebra is its value at identity, ${\mathfrak{ts}^3 = \left\{ \bm{\xi} \in \euclideanspace^8 : \bm{\xi} + \bm{\xi}^* = 0 \right\}}$, i.e., the space of pure dual quaternions $\bm{\xi} = (0, \bm{\omega}) + \varepsilon\,(0, \bm{v})$ with $\bm{\omega}, \bm{v} \in \euclideanspace^3$. We refer to~\cite{dantam2020dualquats} for the exponential and logarithmic maps.

As summarized in Table~\ref{tab:representations}, no pose representation is uniformly preferable: each trades off uniqueness, compactness, and the degree of coupling between position and orientation. These trade-offs, together with the remaining design factors, are assessed empirically in \cref{sec:experiments}.

\subsection{Tangent Space in Which Velocities Are Learned}
\label{sec:vel-tangent-space}

The network output $f_\theta$, interpreted as a state velocity, can be placed at two geometric locations: the local, state-dependent tangent space $\tangentspace{\bm{x}}{\manifold}$ or the identity tangent space $\tangentspace{\bm{e}}{\manifold}$, i.e., the Lie algebra. On a Lie group, the latter arises naturally from the group logarithmic map, as the displacement between two consecutive states $\bm{x}_t$ and $\bm{x}_{t+1}$ lies in the Lie algebra, i.e., $\bm{\xi}_t \!=\! \log\!\left(\bm{x}_t^{-1}\bm{x}_{t+1}\right) / \Delta t \!\in\! \lalg$. The Lie algebra element $\bm{\xi}_t$ relates to the velocity $\dot{\bm{x}}_t$ in the local tangent space $\tangentspace{\bm{x}_t}{\manifold}$ via the left-trivialized velocity $\dot{\bm{x}}_t \!=\! \bm{x}_t\,\bm{\xi}_t$. Accordingly, the next state is obtained via the group exponential map as
\begin{equation}
    \bm{x}_{t+1} = \bm{x}_t \exp\!\left( 
    \begin{cases}
        \Delta t\,\bm{\xi}_t & \text{if } \bm{\xi}_t=f_\theta(\bm{x}_t) \in \lalg \\
        \Delta t \,\bm{x}_t^{-1}\dot{\bm{x}}_t & \text{if } \dot{\bm{x}}_t=f_\theta(\bm{x}_t) \in \tangentspace{\bm{x}_t}{\manifold}
    \end{cases}
    \right).
\end{equation}

Note that the Lie algebra option is available only when the state space is endowed with a group structure. On a general Riemannian manifold, the local tangent space is the natural setting, i.e., $\dot{\bm{x}}_t\!=\!f_\theta(\bm{x}_t) \!\in\! \tangentspace{\bm{x}_t}{\manifold}$, and the next state is obtained via the Riemannian exponential map.

\subsection{Velocity Reference Frame}
\label{sec:velocity-reference-frame}
The relation $\dot{\bm{x}}_t \!=\! \bm{x}_t\,\bm{\xi}_t$ used in Section~\ref{sec:vel-tangent-space} implicitly selects one of two ways of identifying the local tangent space $\tangentspace{\bm{x}}{\manifold}$ with the Lie algebra (see Section~\ref{subsec:GeometricFoundations}). Specifically, the left translation yields the \emph{body-frame} velocity $\bm{\xi}_{b} \!=\! \bm{x}^{-1}\dot{\bm{x}}$, and the right translation yields the \emph{spatial-frame} velocity $\boldsymbol{\xi}_{s} \!=\! \dot{\bm{x}}\bm{x}^{-1}$. Both velocities are related by the adjoint map, $\boldsymbol{\xi}_{s} = \operatorname{Ad}_{\bm{x}}\boldsymbol{\xi}_{b}$. The corresponding state updates are
\begin{equation}
    \bm{x}_{t+1} = \bm{x}_t \exp(\Delta t \, \bm{\xi}_{b,t}) = \exp(\Delta t \, \bm{\xi}_{s,t})\, \bm{x}_t .
\end{equation}
Consequently, when the network predicts velocities in the Lie algebra, the same output $f_\theta(\bm{x}_t)$ generates different motions depending on the frame in which it is
interpreted.


\subsection{Velocity Parametrization}
\label{sec:vel-parametrization}

Given the tangent space in which the velocity is learned, we select a parametrization of the network output $f_\theta(\bm{x}_t)$ as an element of that space either by using a minimal set of coordinates with respect to a fixed basis, or by projecting predictions from the ambient Euclidean space.

When velocities are represented in the Lie algebra, a basis can be chosen once, so that its elements are expressed through a minimal set of coordinates. The network then directly outputs $(\bm{\omega}^\trsp, \bm{v}^\trsp)^\trsp\!=\!f_\theta(\bm{x}_t)\in\euclideanspace^6$, which is mapped to the corresponding Lie algebra element with the \emph{wedge} operator ${}^\wedge\!:\!\mathbb{R}^{6}\!\rightarrow\!\lalg$~\cite{sola2021microlietheorystate}. 
On $\SEthree$, the wedge $(\bm{\omega}, \bm{v})^\wedge$ is the $4 \times 4$ matrix of $\mathfrak{se}(3)$. On $\euclideanspace^{3} \times \mathcal{S}^{3}$, it leaves the linear part unchanged and pads the angular one with a zero scalar part as $\bm{\omega}^\wedge = (0, \bm{\omega})$, while on $\mathcal{TS}^{3}$ both parts are padded as $(\bm{\omega}, \bm{v})^\wedge = (0, \bm{\omega}) + \varepsilon (0, \bm{v})$.



The second option, valid for any choice of tangent space, exploits the embedding $\mathcal{M} \subseteq \mathbb{R}^n$ of the manifold in an ambient Euclidean space. In this case, tangent vectors are elements of $\mathbb{R}^n$ constrained to lie in $\mathcal{T}_{\bm{x}}\mathcal{M}$. 
The network $f_\theta(\bm{x}_t)$ produces an unconstrained output in $\mathbb{R}^n$, which is then projected onto the tangent space of interest via the projection operator $\Pi_{\bm{x}} : \mathbb{R}^n \to \mathcal{T}_{\bm{x}}\mathcal{M}$, yielding the velocity
\begin{equation}
    \dot{\bm{x}} = \Pi_{\bm{x}}\left(f_\theta(\bm{x})\right)
    \in \mathcal{T}_{\bm{x}}\mathcal{M}.
\end{equation}
The operator is 
${\Pi_{\bm{x}}(\bm{v}) \!=\! \left( \bm{I} - \bm{J}_{\bm{g}}^{\top}
    \left( \bm{J}_{\bm{g}} \bm{J}_{\bm{g}}^{\top} \right)^{-1} \bm{J}_{\bm{g}} \right) \bm{v}}$,
where $\bm{g} \!:\! \mathbb{R}^{n} \!\to\! \mathbb{R}^{n-m}$ collects the implicit constraints defining the manifold as $\mathcal{M} \!=\! \left\{ \bm{x} \in \mathbb{R}^{n} \;\middle|\; \bm{g}(\bm{x}) = \bm{0} \right\}$,
and its Jacobian $\bm{J}_{\bm{g}}$ is assumed to have maximal rank $n-m$ on $\mathcal{M}$~\cite{lee2025behavior}.
Note that this construction applies to both Lie groups and Riemannian manifolds. In the former case, if the velocity is represented in the Lie algebra, the corresponding projection becomes state-independent. Table~\ref{tab:velocity-projections} summarizes the projection operators for the state representations considered in this work. 








\begin{table}[t]
\centering
\caption{Projection of ambient-space velocities onto $\mathcal{T}_{\bm{x}}\manifold$.}
\label{tab:velocity-projections}
\renewcommand{\arraystretch}{1.1}
\setlength{\tabcolsep}{3pt}
\footnotesize
\resizebox{\linewidth}{!}{
\begin{tabular}{lll}
\toprule
\textbf{Representation} &
\textbf{Network output} &
\textbf{Projected velocity $\Pi_{\bm{x}}(\bm{v})\in\tangentspace{\bm{x}}{\manifold}$} \\
\midrule

$\euclideanspace^6$
&
$\bm{v}\in\mathbb{R}^{6}$
&
$\bm{v}$
\\[0.5ex]

$\SEthree$
&
$\bm{v}_p\in\mathbb{R}^{3}$,
$\bm{V}_R\in\mathbb{R}^{3\times3}$
&
$\displaystyle
\left(\bm{v}_p, \,
\frac{1}{2}(\bm{V}_R-\bm{R}\bm{V}_R^\top\bm{R})
\right)$
\\[1ex]

$\mathbb{R}^{3}\times\mathcal{S}^{3}$
&
$\bm{v}_p\in\mathbb{R}^{3}$,
$\bm{v}_q\in\mathbb{R}^{4}$
&
$\displaystyle
\left(
\bm{v}_p,\,
\bm{v}_q-(\bm{q}^{\top}\bm{v}_q)\bm{q}
\right)$
\\[1ex]

$\mathcal{TS}^{3}$
&
$\bm{v}\in\mathbb{R}^{8}$
&
$\left(\bm{I}-\left(\begin{smallmatrix}
\bm{\sigma}_r \bm{\sigma}_r^\top
+ \dfrac{\bm{\sigma}_d \bm{\sigma}_d^\top}
{\|\bm{\sigma}_d\|^2 + 1}
&
\dfrac{\bm{\sigma}_d \bm{\sigma}_r^\top}
{\|\bm{\sigma}_d\|^2 + 1}
\\[1.2ex]
\dfrac{\bm{\sigma}_r \bm{\sigma}_d^\top}
{\|\bm{\sigma}_d\|^2 + 1}
&
\dfrac{\bm{\sigma}_r \bm{\sigma}_r^\top}
{\|\bm{\sigma}_d\|^2 + 1}
\end{smallmatrix}\right)\right)\bm{v}$
\\

\bottomrule
\end{tabular}
}

\vspace{-0.4cm}
\end{table}

\section{Additional Representation Choices for Stable Dynamical Systems on Manifolds}
\label{sec:StableManifoldDS}
\begin{figure}[tbp]
    \centering
    \includegraphics[width=\columnwidth]{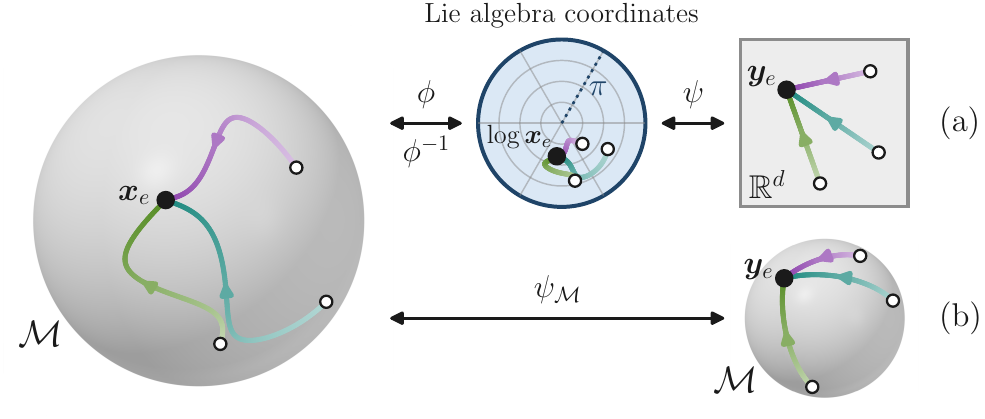}
    \caption{Illustration of stable dynamical systems on smooth manifolds based on diffeomorphisms learned either on (a) Euclidean representations or (b) between manifolds.}
    \label{fig:diffeo-comparison}
    \vspace{-0.4cm}
\end{figure}

The latent Lyapunov approach of Section~\ref{sec:stable-systems} relies on diffeomorphic networks between Euclidean state spaces, which cannot be applied directly when the dynamics evolve on a manifold $\manifold$, as their outputs are not guaranteed to lie on $\manifold$. 
Here, we study two alternatives, illustrated in Figure~\ref{fig:diffeo-comparison}. The first, for Lie groups only, maps states to their Lie algebra, where Euclidean diffeomorphic networks apply with minor modifications. The second operates directly on the state space by employing diffeomorphisms between manifolds.

\subsection{Euclidean Diffeomorphisms}
\label{sec:euc-diffeomorphism}
Following~\cite{urain2022learning,beikmohammadi2024neuralcontractivedynamicalsystems,perezdattari2026letdynamicsflowstable}, the first approach assigns to each state $\bm{x}\in\mathcal{U} \subseteq \mathcal{M}$ a Euclidean representation via a map $\phi \!:\! \mathcal{U} \!\rightarrow\!\mathbb{R}^{d}$, on which a standard Euclidean diffeomorphic network $\psi_{\theta}$ then operates. This construction requires (1) an unconstrained representation of the Lie algebra, and (2) the restriction to a region $\mathcal{U}$ where mapping between the Lie algebra and the manifold is one-to-one.

For the former, the Lie algebra corresponds to a constrained linear subspace of the ambient matrix space, i.e., an unconstrained Euclidean diffeomorphism would not guarantee to output valid Lie algebra elements. Instead, we map states to minimal Lie algebra coordinates $\log(\bm{x})^{\vee} \!\in\! \euclideanspace^{d}$ through the vee operator ${}^\vee\!:\!\lalg\!\to\!\mathbb{R}^{6}$, the inverse of the wedge operator from Section~\ref{sec:vel-parametrization}. The Euclidean diffeomorphic network can then operate directly on this representation.

For the latter, we restrict the Lie algebra coordinates to a region $\Omega \subset \euclideanspace^{d}$ where the exponential map is injective, i.e., within which the correspondence between manifold states and Lie algebra coordinates is one-to-one. Following~\cite{beikmohammadi2024neuralcontractivedynamicalsystems,perezdattari2026letdynamicsflowstable}, we push the boundaries of $\Omega$ to infinity via an invertible function $\rho \!:\! \Omega \!\rightarrow\! \euclideanspace^{d}$, thus mapping the injective region of the Lie algebra coordinates to an unconstrained Euclidean space. 
The complete task-to-latent mapping is given by
\begin{equation}
\label{eq:task-to-latent-lie}
    \bm{y} = \psi_{\theta}\big(\phi(\bm{x})\big)
    \quad \text{with} \quad
    \phi(\bm{x}) = \rho\left(\log(\bm{x})^{\vee}\right).
\end{equation}
Its inverse $\bm{x} = \exp\big([\rho^{-1}(\psi_{\theta}^{-1}(\bm{y}))]^{\wedge}\big)$ shows that $\Omega$ is positively invariant. Namely, since $\rho^{-1}$ maps the unconstrained Euclidean space back into $\Omega$, the recovered Lie algebra coordinates remain within the injective region in which the manifold representation is unique.

For all representations we consider, injectivity constrains only the rotational component of $\bm{\omega}$ of the Lie algebra coordinates, whose injectivity region is the ball of radius $r$, 
${B_r \!=\! \left\{\bm{\omega} \in \mathbb{R}^{3}\;\middle|\;\lVert \bm{\omega} \rVert < r \right\}}$, with $r\!=\!\pi$ for $\SEthree$ and $r\!=\!\pi/2$ for $\euclideanspace^3\times\mathcal{S}^3$ and $\mathcal{TS}^3$. 
The corresponding mapping $\rho_r \!:\! B_r \!\rightarrow\! \euclideanspace^{3}$ is
$\rho_r(\bm{\omega}) \!=\!
    \operatorname{arctanh}
    \left(
        \frac{d}{r}\bm{\omega}
    \right)$, 
where $d\! =\! 1/{\lVert \bm{n} \rVert_{\infty}}$ is the distance from the origin to the boundary of the unit cube along the direction ${\bm{n}\!=\! {\bm{\omega}}/{\lVert \bm{\omega} \rVert}}$, see~\cite{perezdattari2026letdynamicsflowstable} for details. 

\subsection{Manifold Diffeomorphisms}
\label{sec:non-euclidean-diffeomorphims}
The previous approach maps the state space onto the Lie algebra before feeding it to the diffeomorphism. An alternative method is to build on diffeomorphisms built on neural manifold ODEs~\cite{zhang2022learning,lou2020neuralmanifoldordinarydifferential}, thereby avoiding the intermediate Euclidean representation. Unlike the previous approach, this construction applies more generally to both Lie groups and Riemannian manifolds.


The diffeomorphism $\psi_{\manifold,\theta}\!:\!\mathcal{X}\!\to\!\mathcal{Y}$ from the task to the latent manifold $\mathcal{X}\!=\!\mathcal{Y}\!=\!\manifold$ is defined as the flow of a learnable vector field $u_{\theta}$ as ${\bm{y}_t \!=\! \psi_{\manifold,\theta}(\bm{x}_t) \!=\! \bm{z}(1)}$ with ${\bm{z}(0) \!=\! \bm{x}_t}$ and $s \!\in\! [0,1]$ the integration variable. Its inverse is obtained by integrating backwards in $s$.
This construction requires (1) stable latent dynamics that evolve on $\manifold$, (2) the flow defining the diffeomorphism $\psi_{\theta}$ to evolve on $\manifold$, and (3) task-space velocities $\dot{\bm{x}}$ obtained via the inverse pushforward of $\psi_{\theta}$ to lie on $\mathcal{T}_{\bm{x}_t}\manifold$~\cite{zhang2022learning}.

For (1), the stable latent dynamics are usually defined to follow geodesics towards the equilibrium $\bm{y}_{\textrm{e}}$ as
\begin{equation}
    \dot{\bm{y}_t}
    =
    k_{+}(\bm{y}_t)
    \frac{
        \log\left(\bm{y}_t^{-1} \bm{y}_{\textrm{e}}\right)
    }{
        \left\lVert
            \log\left(\bm{y}_t^{-1}\bm{y}_{\textrm{e}}\right)
        \right\rVert
    },
    \qquad
    \bm{y}_t \neq \bm{y}_{\textrm{e}},
\end{equation}
with $\dot{\bm{y}}_t\!=\!\bm{0}$ at $\bm{y}_t\!=\!\bm{y}_{\textrm{e}}$ and where $k_{+}:\mathcal{L}\rightarrow\euclideanspace_{\geq 0}$ is a learnable step size that can be implemented, for instance, as an MLP with a final softplus activation to ensure positivity. The logarithmic map returns the tangent direction from the current state toward the equilibrium, yielding the manifold counterpart of the Euclidean steepest-descent dynamics. The stable latent dynamics are defined similarly for Riemannian manifolds by using the Riemannian logarithmic map $\text{Log}_{\bm{y}}\left(\bm{y}_{\textrm{e}}\right)$, and the Riemannian norm $\| \cdot \|_{\bm{y}}$, see~\cite{zhang2022learning}.

For (2), the flow remains on the manifold by projecting the learned vector field similar to Section~\ref{sec:vel-tangent-space}, as
\begin{equation}
    \frac{d\bm{z}_s}{ds}
    =
    \Pi_{\bm{z}_s}
    \left(
        u_{\theta}\big(s,\bm{z}_s\big)
    \right)
    \in
    \mathcal{T}_{\bm{z}(s)}\mathcal{M},
\end{equation}
where it is integrated numerically using the first-order step 
$\bm{z}_{s+1}
 \! = \!
    \bm{z}_s\exp
    \left(
        \Delta s\,\bm{\xi}_s
    \right)$,
where $\exp$ is the Lie group exponential map and $\bm{\xi}_s$ is the tangent velocity expressed in the Lie algebra, e.g., in the body frame, $\bm{\xi}_s \!=\! \bm{z}_s^{-1}\,\tfrac{d\bm{z}_s}{ds}$. The same principle can be applied to Riemannian manifolds by using the Riemannian exponential as $\bm{z}_{s+1} \!=\! \text{Exp}_{\bm{z}_s}\!\left(\Delta s\,\tfrac{d\bm{z}_s}{ds}\right)$~\cite{zhang2022learning}.

Finally, for (3), the task space velocity is obtained via the inverse of the pushforward as in~\eqref{eq:inv-pushforward}, with an additional projection to the current task space state, namely,
\begin{equation}
    \dot{\bm{x}}_t
    =
    \Pi_{\bm{x}}
    \left(
        \bm{J}^{-1}_{\psi_{\theta}}(\bm{x}_t)
        \dot{\bm{y}}_t
    \right),
\end{equation}
required as the inverse Jacobian yields an ambient space velocity which is not guaranteed to lie on $\mathcal{T}_{\bm{x}_t}\manifold$.

\section{Experiments}
\label{sec:experiments}

\begin{table}[t]
    \centering
    \footnotesize
    \renewcommand{\arraystretch}{1.28}
    \setlength{\tabcolsep}{2.8pt}
    \caption{
        Summary of the evaluated formulations for each pose representation. Note that, for the flat baseline on $\euclideanspace^{6}$, the configurations collapse into a single formulation per model, reported in the configurations marked with $^{*}$.
    }
    \label{tab:experiment-summary}
    \resizebox{\linewidth}{!}{
    \begin{tabular}{@{}lccccccc@{}}
        \toprule
        \multirow{2}{*}{\makecell[c]{\textbf{Config.}\\\textbf{ID}}}
        & \multirow{2}{*}{\makecell[c]{\textbf{Input}\\\textbf{space}}}
        & \multirow{2}{*}{\makecell[c]{\textbf{Vel. space}\\\textbf{} (\ref{sec:vel-tangent-space})}}
        & \multirow{2}{*}{\makecell[c]{\textbf{Frame}\\(\ref{sec:velocity-reference-frame})}}
        & \multirow{2}{*}{\makecell[c]{\textbf{Param.}\\(\ref{sec:vel-parametrization})}}
        & \multirow{2}{*}{\makecell[c]{\textbf{DS}\\\textbf{(MLP)}}}
        & \multicolumn{2}{c}{\textbf{Stable DS}} \\
        & & & & 
        & 
        & $\bm{\psi}$ (\ref{sec:euc-diffeomorphism})
        & $\bm{\psi}_{\mathcal{M}}$ (\ref{sec:non-euclidean-diffeomorphims}) \\
        \midrule

        $\lalg_\textsc{spatial}^\wedge$
        & \multirow{2}{*}{$\manifold$}
        & \multirow{2}{*}{$\lalg$}
        & Spatial
        & \multirow{2}{*}{$(\cdot)^{\wedge}$}
        & \cmark & \xmark & \xmark \\
        $\lalg_\textsc{body}^\wedge$
        & & & Body &
        & \cmark & \xmark & \xmark \\
        \midrule

        $\tangentspace{\bm{e}}{\manifold}^{\Pi_{\bm{e}}}$
        & $\manifold$
        & $\lalg$
        & Body
        & $\Pi_{\bm{e}}$
        & \cmark & \xmark & \xmark \\
        \midrule

        $\tangentspace{\bm{x}}{\manifold}^{\Pi_{\bm{x}}}$
        & $\manifold$
        & $\tangentspace{\bm{x}}{\manifold}$
        & --
        & $\Pi_{\bm{x}}$
        & \cmarkstar & \xmark & \cmark \\
        \midrule

        ${}^\vee\lalg_{\textsc{spatial}}^\wedge$
        & \multirow{2}{*}{$\lalg$}
        & \multirow{2}{*}{$\lalg$}
        & Spatial
        & \multirow{2}{*}{$(\cdot)^{\wedge}$}
        & \xmark & \cmarkstar & \xmark \\${}^\vee \lalg_{\textsc{body}}^\wedge$
        & & & Body &
        & \xmark & \cmark & \xmark \\
        \bottomrule
    \end{tabular}
    }
    \vspace{-0.4cm}
\end{table}

Our objective is to compare the design choices available for learning full-pose dynamical systems and to assess their practical effects on performance. 
Table~\ref{tab:experiment-summary} lists the evaluated configurations, each of which is instantiated for every pose representation from Section~\ref{subsec:manifold-repr}. We evaluate a full-pose dynamical system whose vector field is parametrized by an MLP, which isolates the effect of the geometric design choices in the absence of stability constraints, alongside the two stable formulations of Section~\ref{sec:StableManifoldDS}.
Note that not all combinations are compatible, e.g., Euclidean diffeomorphisms $\bm{\psi}$ (Section~\ref{sec:euc-diffeomorphism}) operate only on minimal Lie algebra coordinates, while manifold diffeomorphisms $\bm{\psi}_{\mathcal{M}}$ (Section~\ref{sec:non-euclidean-diffeomorphims}) operate on local tangent spaces. Therefore, the remaining configurations are only evaluated with MLPs. 
Moreover, the configuration $\tangentspace{\bm{e}}{\manifold}^{\Pi_{\bm{e}}}$ is intermediate between $\tangentspace{\bm{x}}{\manifold}^{\Pi_{\bm{x}}}$ and the minimal-coordinate configurations, thereby disentangling the choice of tangent space from that of the velocity parametrization. For this configuration, we fix the body reference frame, as it is not the focus of the comparison.

\begin{table}[tb]
\centering
\footnotesize
\setlength{\tabcolsep}{3pt}
\renewcommand{\arraystretch}{1.05}
\caption{Comparison across manifold representations of the pose for the full-pose DS (MLP) on the FastUMI dataset. Accuracy metrics are averaged over the $22$ tasks.}
\label{tab:22-task-metrics-mlp}
\begin{tabular}{@{}l cccc@{}}
\toprule
Config. ID
  & $\euclideanspace^{6}$ & $\SEthree$
  & $\euclideanspace^{3}\!\times\!\mathcal{S}^3$ & $\mathcal{TS}^3$ \\
\midrule
\multicolumn{5}{c}{\textsc{rmse} $\downarrow$} \\
\midrule
$\lalg_\textsc{spatial}^\wedge$ & \textemdash & $\mathbf{.321 \pm .089}$ & $.379 \pm .118$ & $.345 \pm .108$ \\
$\lalg_\textsc{body}^\wedge$ & \textemdash & $\mathbf{.343 \pm .081}$ & $.370 \pm .117$ & $.354 \pm .081$ \\
$\tangentspace{x}{\manifold}^{\Pi_x}$ & $.335 \pm .084$ & $\mathbf{.279 \pm .100}$ & $.356 \pm .101$ & $.317 \pm .097$ \\
\midrule
\multicolumn{5}{c}{\textsc{fd} $\downarrow$} \\
\midrule
$\lalg_\textsc{spatial}^\wedge$ & \textemdash & $\mathbf{.360 \pm .126}$ & $.459 \pm .153$ & $.414 \pm .184$ \\
$\lalg_\textsc{body}^\wedge$ & \textemdash & $\mathbf{.401 \pm .163}$ & $.439 \pm .164$ & $.428 \pm .171$ \\
$\tangentspace{x}{\manifold}^{\Pi_x}$ & $.403 \pm .155$ & $\mathbf{.308 \pm .131}$ & $.415 \pm .151$ & $.371 \pm .135$ \\
\midrule
\multicolumn{5}{c}{\textsc{dtwd} $\downarrow$} \\
\midrule
$\lalg_\textsc{spatial}^\wedge$ & \textemdash & $\mathbf{.141 \pm .051}$ & $.192 \pm .084$ & $.153 \pm .077$ \\
$\lalg_\textsc{body}^\wedge$ & \textemdash & $.151 \pm .057$ & $.181 \pm .074$ & $\mathbf{.150 \pm .053}$ \\
$\tangentspace{x}{\manifold}^{\Pi_x}$ & $.162 \pm .071$ & $\mathbf{.115 \pm .055}$ & $.173 \pm .071$ & $.130 \pm .052$ \\
\bottomrule
\end{tabular}
\vspace{-0.4cm}
\end{table}

\subsection{Datasets and Metrics}

The \emph{FastUMI} dataset~\cite{zhaxizhuoma2025fastumiscalablehardwareindependentuniversal} contains demonstrations for $22$ manipulation tasks, on which we evaluate the MLP configurations of Table~\ref{tab:experiment-summary}. For the stable configurations, we trim the final segment of each demonstration when the end-effector returns to its initial pose, so that all demonstrations of all tasks terminate at the task-completion pose. We use only the recorded end-effector poses, as the visual observations provided by FastUMI are outside the scope of this work.

To complement FastUMI, we introduce a synthetic \emph{screwdriving} task designed to stress the orientation representations. The demonstrations consist of three constant-twist trajectories in which the pose translates along a straight line while completing four full revolutions about its $z$-axis. The screw axis is tilted such that the pitch angle of the roll--pitch--yaw parametrization approaches the gimbal-lock singularity at $\pm 90^\circ$ twice per revolution. 
Together with the wrapping discontinuities exposed by the repeated revolutions, this provides a controlled setting with large orientation variations and near-singular configurations.



We report the root mean squared error (RMSE), Fréchet distance (FD), and the dynamic time warping distance (DTWD), commonly used to evaluate accuracy~\cite{rana2020euclideanizing,perez2023stable}, computed using geodesic distance.
For each metric, we report the mean and standard deviations averaged over $5$ seeds. 



\subsection{Results}

\begin{table}[tb]
\centering
\footnotesize
\setlength{\tabcolsep}{3pt}
\renewcommand{\arraystretch}{1.05}

\definecolor{tableblue}{RGB}{232,238,243}

\caption{
Comparison across manifold representations of the pose on the trimmed
$22$-task FastUMI dataset. Accuracy metrics are averaged over the $22$ tasks.
}
\label{tab:10-task-metrics-all-models}

\begin{tabular}{@{}l cccc@{}}
\toprule
Config. ID
  & $\euclideanspace^{6}$
  & $\SEthree$
  & $\euclideanspace^{3}\!\times\!\mathcal{S}^3$
  & $\mathcal{TS}^3$ \\
\midrule

\cellcolor{tableblue}\textbf{\textsc{rmse} $\downarrow$}
  & \multicolumn{4}{l}{\textbf{Full-pose DS (MLP) }} \\
\addlinespace[2pt]
$\lalg_\textsc{spatial}^\wedge$
  & \textemdash
  & $\mathbf{.242 \pm .096}$
  & $.258 \pm .102$
  & $.256 \pm .094$ \\
$\lalg_\textsc{body}^\wedge$
  & \textemdash
  & $\mathbf{.233 \pm .091}$
  & $.253 \pm .102$
  & $.254 \pm .093$ \\
$\tangentspace{e}{\manifold}^{\Pi_e}$
  & \textemdash
  & $\mathbf{.240 \pm .101}$
  & $.257 \pm .102$
  & $.259 \pm .089$ \\
$\tangentspace{x}{\manifold}^{\Pi_x}$
  & $.235 \pm .107$
  & $\mathbf{.229 \pm .097}$
  & $.257 \pm .103$
  & $.244 \pm .092$ \\

\addlinespace[3pt]
&
  \multicolumn{4}{l}{\textbf{Full-pose stable DS}} \\
\addlinespace[2pt]
$\tangentspace{x}{\manifold}^{\Pi_x}$
  & \textemdash
  & $\mathbf{.161 \pm .055}$
  & $.169 \pm .057$
  & $.171 \pm .056$ \\
${}^\vee\lalg_{\textsc{spatial}}^\wedge$
  & $\mathbf{.159 \pm .055}$
  & $.203 \pm .084$
  & $.199 \pm .074$
  & $.209 \pm .079$ \\
${}^\vee\lalg_{\textsc{body}}^\wedge$
  & \textemdash
  & $.200 \pm .077$
  & $\mathbf{.193 \pm .072}$
  & $.214 \pm .076$ \\

\midrule

\cellcolor{tableblue}\textbf{\textsc{fd} $\downarrow$}
  & \multicolumn{4}{l}{\textbf{Full-pose DS (MLP) }} \\
\addlinespace[2pt]
$\lalg_\textsc{spatial}^\wedge$
  & \textemdash
  & $.243 \pm .098$
  & $.253 \pm .096$
  & $\mathbf{.235 \pm .099}$ \\
$\lalg_\textsc{body}^\wedge$
  & \textemdash
  & $\mathbf{.224 \pm .089}$
  & $.245 \pm .077$
  & $.225 \pm .087$ \\
$\tangentspace{e}{\manifold}^{\Pi_e}$
  & \textemdash
  & $\mathbf{.225 \pm .090}$
  & $.254 \pm .076$
  & $.238 \pm .100$ \\
$\tangentspace{x}{\manifold}^{\Pi_x}$
  & $.225 \pm .099$
  & $\mathbf{.225 \pm .086}$
  & $.246 \pm .093$
  & $.230 \pm .099$ \\

\addlinespace[3pt]
&
  \multicolumn{4}{l}{\textbf{Full-pose stable DS}} \\
\addlinespace[2pt]
$\tangentspace{x}{\manifold}^{\Pi_x}$
  & \textemdash
  & $\mathbf{.119 \pm .040}$
  & $.125 \pm .038$
  & $.132 \pm .039$ \\
${}^\vee\lalg_{\textsc{spatial}}^\wedge$
  & $\mathbf{.115 \pm .048}$
  & $.149 \pm .053$
  & $.161 \pm .056$
  & $.165 \pm .065$ \\
${}^\vee\lalg_{\textsc{body}}^\wedge$
  & \textemdash
  & $\mathbf{.154 \pm .061}$
  & $.162 \pm .065$
  & $.187 \pm .087$ \\

\midrule

\cellcolor{tableblue}\textbf{\textsc{dtwd} $\downarrow$}
  & \multicolumn{4}{l}{\textbf{Full-pose DS (MLP)}} \\
\addlinespace[2pt]
$\lalg_\textsc{spatial}^\wedge$
  & \textemdash
  & $\mathbf{.069 \pm .031}$
  & $.085 \pm .042$
  & $.074 \pm .045$ \\
$\lalg_\textsc{body}^\wedge$
  & \textemdash
  & $\mathbf{.064 \pm .028}$
  & $.079 \pm .033$
  & $.067 \pm .030$ \\
$\tangentspace{e}{\manifold}^{\Pi_e}$
  & \textemdash
  & $\mathbf{.061 \pm .030}$
  & $.081 \pm .029$
  & $.073 \pm .037$ \\
$\tangentspace{x}{\manifold}^{\Pi_x}$
  & $.070 \pm .041$
  & $\mathbf{.057 \pm .025}$
  & $.081 \pm .042$
  & $.068 \pm .036$ \\

\addlinespace[3pt]
&
  \multicolumn{4}{l}{\textbf{Full-pose stable DS}} \\
\addlinespace[2pt]
$\tangentspace{x}{\manifold}^{\Pi_x}$
  & \textemdash
  & $\mathbf{.042 \pm .010}$
  & $.049 \pm .013$
  & $.049 \pm .013$ \\
${}^\vee\lalg_{\textsc{spatial}}^\wedge$
  & $\mathbf{.040 \pm .010}$
  & $.058 \pm .022$
  & $.063 \pm .023$
  & $.060 \pm .024$ \\
${}^\vee\lalg_{\textsc{body}}^\wedge$
  & \textemdash
  & $\mathbf{.057 \pm .025}$
  & $.062 \pm .021$
  & $.067 \pm .032$ \\

\bottomrule
\end{tabular}
\vspace{-0.3cm}
\end{table}
Table~\ref{tab:22-task-metrics-mlp} reports the accuracy of the unconstrained MLPs across all $22$ FastUMI tasks. Homogeneous matrices on $\SEthree$ are slightly more accurate across all configurations and metrics, except the body-frame variant for DTWD, where unit dual quaternions perform best. 
The pattern is similar in Table~\ref{tab:10-task-metrics-all-models}, which reports accuracy on the trimmed FastUMI dataset for both the MLPs and stable models. However, in both cases, the differences between representations remain within the reported standard deviations, so that none displays a consistent advantage.  This is perhaps unsurprising, as no single pose representation became standard in the literature.

\begin{table}[tbp]
  \centering
  \footnotesize
  \caption{Comparison across configurations on the trimmed $22$-task FastUMI dataset. Accuracy metrics are averaged over tasks and representations (except Euler angles). 
  }
  \label{tab:compare-variants}
  \begin{tabular}{@{}ll ccc@{}}
    \toprule
    Model & Config. ID & RMSE $\downarrow$ & FD $\downarrow$ & DTWD $\downarrow$ \\
    \midrule
    MLP & $\lalg_\textsc{spatial}^\wedge$ & $.252 \pm .096$ & $.244 \pm .096$ & $.076 \pm .040$ \\
     & $\lalg_\textsc{body}^\wedge$ & $.246 \pm .094$ & $.231 \pm .084$ & $.070 \pm .030$ \\
     & $\tangentspace{e}{\manifold}^{\Pi_e}$ & $.252 \pm .096$ & $.239 \pm .089$ & $.072 \pm .033$ \\
     & $\tangentspace{x}{\manifold}^{\Pi_x}$ & $.243 \pm .097$ & $.234 \pm .092$ & $.069 \pm .036$ \\
     \midrule
         $\psi_\manifold$ & $\tangentspace{x}{\manifold}^{\Pi_x}$ & $\mathbf{.167 \pm .055}$ & $\mathbf{.125 \pm .039}$ & $\mathbf{.047 \pm .013}$ \\
    \addlinespace
    $\psi$ & ${}^\vee\lalg_{\textsc{spatial}}^\wedge$ & $.204 \pm .078$ & $.158 \pm .058$ & $.060 \pm .023$ \\
     & ${}^\vee\lalg_{\textsc{body}}^\wedge$ & $.202 \pm .074$ & $.168 \pm .072$ & $.062 \pm .026$ \\
    \addlinespace
    \bottomrule
  \end{tabular}
  \vspace{-0.5cm}
\end{table}
\begin{table}[htbp]
  \centering
  \footnotesize
  \caption{
  Friedman ($p$-value) and Nemenyi (mean rank) tests for the $3$ diffeomorphism variants of Table~\ref{tab:compare-variants}.
}
  \label{tab:variant-friedman}
  \begin{tabular}{@{}l c c cc@{}}
    \toprule
     & & \multicolumn{3}{c}{Mean rank $\downarrow$} \\
    \cmidrule(l){3-5}
     & & \multicolumn{1}{c}{$\psi_\manifold$} & \multicolumn{2}{c}{$\psi$} \\
    \cmidrule(lr){3-3} \cmidrule(l){4-5}
    Metric & $p$-value & $\tangentspace{x}{\manifold}^{\Pi_x}$ & ${}^\vee\lalg_{\textsc{spatial}}^\wedge$ & ${}^\vee\lalg_{\textsc{body}}^\wedge$ \\
    \midrule
    RMSE & $8.9 \cdot 10^{-8}$ & $\mathbf{1.09}$ & $2.45$ & $2.45$ \\
    FD   & $3.9 \cdot 10^{-5}$ & $\mathbf{1.27}$ & $2.23$ & $2.50$ \\
    DTWD & $2.1 \cdot 10^{-5}$ & $\mathbf{1.23}$ & $2.36$ & $2.41$ \\
    \midrule
    \multicolumn{2}{@{}l}{Nemenyi critical difference}
      & \multicolumn{3}{c}{$0.707$} \\
    \bottomrule
  \end{tabular}
  \vspace{-0.4cm}
\end{table}

Table~\ref{tab:compare-variants} compares the model and configurations aggregated over pose representations, highlighting the influence of the choices of diffeomorphism and velocity space on accuracy. In particular, manifold diffeomorphisms whose vector field network outputs ambient space vectors projected onto local tangent spaces $\mathcal{T}_{\bm{x}}\manifold$ achieve the best accuracy across all metrics. Following~\cite{demsar2006statisticalcomparisonsofclassifiersovermultipledatasets}, Table~\ref{tab:variant-friedman} reports, for each metric, the Friedman test $p$-value, the Nemenyi critical difference, and the mean rank of each configuration. Under the Nemenyi test, two configurations differ significantly when their mean ranks differ by more than the critical difference. The Friedman $p$-test finds significant differences between configurations on all accuracy metrics $(p \!<\! 0.05)$, and the post-hoc Nemenyi test ranks the manifold diffeomorphism $\tangentspace{\bm{x}}{\manifold}^{\Pi_x}$ significantly ahead of both Euclidean diffeomorphisms ${}^\vee\lalg_{\textsc{spatial}}^\wedge$ and ${}^\vee\lalg_{\textsc{body}}^\wedge$ on all three metrics.

We conjecture that this gap originates in the underlying geometry, specifically in the representation of the network input. The manifold diffeomorphism $\psi_{\manifold}$ of Section~\ref{sec:non-euclidean-diffeomorphims} has to learn a single mapping, namely the mapping carrying the task-space demonstrations onto the latent manifold. The Euclidean diffeomorphism $\psi$ from Section~\ref{sec:euc-diffeomorphism} must additionally undo the distortion of the distances between positions $\bm{x}\!\in\!\manifold$ introduced by mapping them in the Lie algebra via $\phi$~\eqref{eq:task-to-latent-lie} before feeding them as input to the vector field network. Such distortions are inherent to direct projections of manifold data onto a single tangent space~\cite{jaquier2024unraveling}, which is intuitively due to the fact that a sphere cannot be pressed flat without stretching or tearing it. 


Tables~\ref{tab:22-task-metrics-mlp}-\ref{tab:compare-variants} further indicate that the velocity reference frame does not significantly affect the accuracy for both unconstrained DS and stable DS. This suggests that the velocity reference frame can be chosen freely for convenience, e.g., based on available sensors or downstream controller.

\begin{figure}[tbp]
  \centering
  \includegraphics[width=\columnwidth]{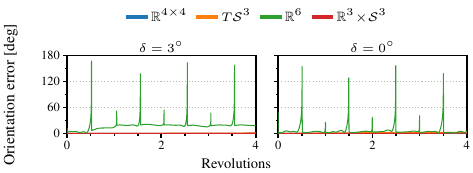}
  \caption{Orientation error for all manifold representations of poses on the screwdriving dataset with four revolutions. $\delta$ is the smallest angular distance to the gimbal lock.}
  \label{fig:orientation-error-screwdriving}
  \vspace{-0.4cm}
\end{figure}

Figure~\ref{fig:orientation-error-screwdriving} shows the orientation errors obtained for all representations on two screwdriving motions, each approaching the gimbal-lock angle within $\delta$ degrees, illustrating a near miss of ($\delta\!=\!3^\circ$) and a crossing through ($\delta\!=\!0^\circ$). Error spikes occur at every half revolution for the Euler angle representations, while all other representations maintain near-zero error across all four revolutions. These spikes coincide with configurations where the orientation approaches a gimbal-lock singularity, highlighting the unsuitability of Euler angles in this setting. Such abrupt, large-magnitude errors are particularly problematic when deploying the learned dynamical systems as control policies, as the resulting discontinuous commands induce unsafe, potentially damaging motions.

\section{Conclusion}

This paper presented a rigorous overview of representation choices for learning stable full-pose dynamical systems on smooth manifolds, and compared the resulting configurations empirically. We evaluated three models, two of which enforce asymptotic stability by construction, along four design axes: (1) the manifold representation of the pose, (2) the tangent space in which velocities are learned, (3) the velocity reference frame, and (4) the velocity parametrization. 

Our results indicate that the geometry of the diffeomorphism proves decisive, as diffeomorphisms between manifolds whose vector field network outputs ambient space vectors projected onto local tangent spaces yielded the highest reconstruction accuracy across all representations. In contrast, the manifold representation of the pose and the velocity reference frame have little effect, and can therefore be chosen as a function of the task at hand. The exception is the fully Euclidean baseline, as positions with Euler angles degrade sharply near gimbal lock where all other representations remain well-behaved, showing the importance of considering the geometry of the state space.

\appendices
\bibliographystyle{IEEEtran}
\bibliography{references}
%

%








\end{document}